\documentclass[10pt,cameraready]{ieeeconf}

\usepackage{booktabs}
\usepackage{multirow}

\hypersetup{
    colorlinks=true,
    citecolor=blue,
    linkcolor=blue,
    urlcolor=blue
}
\usepackage{booktabs}
\usepackage{multirow}
\ifdefined\XeTeXversion
  \usepackage{fontspec}
\fi

\title{Q-Dual: Decoupled Fast-Slow Visual Reinforcement Learning for Image Quality Assessment}
\addauthor{Long Tang}{1}
\addauthor{Guoquan Zheng}{2}
\addauthor{Jie Hao}{1}
\addauthor{Yucheng Zhu}{3}
\addauthor{Huiyu Duan}{*,1}
\addauthor{Liang Yuan\thanks{\textsuperscript{*}Corresponding
authors: Huiyu Duan and Liang Yuan.}}{*,1,3}
\addauthor{Guangtao Zhai}{1}

\addaffiliation{1}{School of Integrated Circuits,
Shanghai Jiao Tong University, China}
\affiliationbreak
\addaffiliation{2}{College of Information Science and Technology,
Beijing University of Chemical Technology, China}
\addaffiliation{3}{Institute of Cultural and Creative Industry,
Shanghai Jiao Tong University, China}
\makeatletter
\patchcmd{\ieeeconf@printanonymousauthors}{Anonymous submission}{Anonymous ICME Submission}{}{}
\newcommand{\QDualTeaser}{%
  \begin{minipage}{\textwidth}
    \centering
    \includegraphics[width=0.96\textwidth]{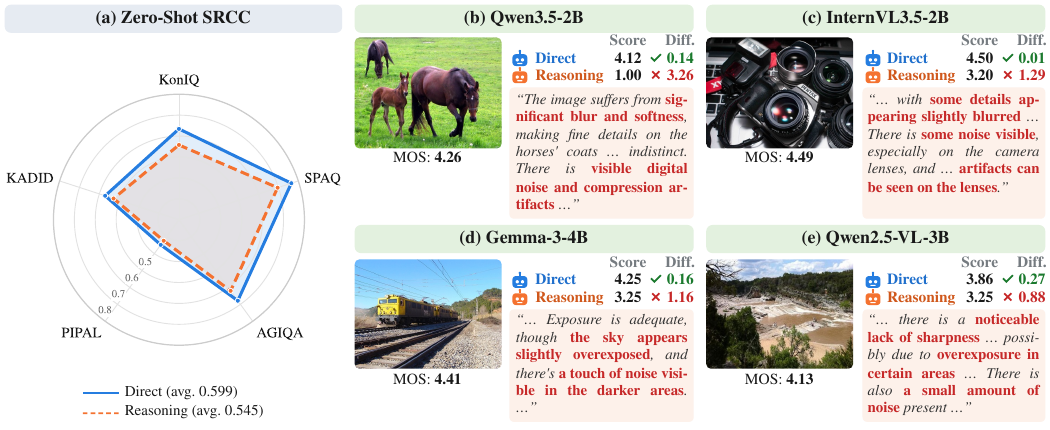}\par
    \def\@captype{figure}%
    \caption{(a) Mean zero-shot SRCC of four pretrained MLLMs under direct scoring and reasoning-before-scoring, computed on images with valid scores in both modes. (b)--(e) Qualitative cases: reasoning before scoring hallucinates defects on high-quality images and underrates them (the two numbers per row denote the predicted \textbf{Score} and absolute error \textbf{Diff.} against MOS).}
    \label{fig_1}
  \end{minipage}\par
  \vspace{\dbltextfloatsep}%
}
\appto\ieeeconf@@maketitle{\QDualTeaser}
\makeatother

\begin{document}
\maketitle

\begin{abstract}
In recent years, blind image quality assessment (BIQA) based on multimodal large language models (MLLMs) has attracted increasing attention. However, existing MLLM-based BIQA paradigms face a trade-off between visual perception and explicit reasoning: forcing explicit reasoning before scoring can induce verbal overshadowing on natural images, whereas direct scoring lacks degradation grounding for out-of-distribution distortions. To address this problem, we propose \textbf{Q-Dual}, a decoupled fast-slow reinforcement learning framework for BIQA. Specifically, a fast pathway directly predicts a holistic quality score, while a slow pathway diagnoses the distortion type and severity, describes the visual evidence, and then gives its own score. 
The two pathways share the same vision-language backbone but are optimized independently, so that explicit reasoning can strengthen visual perception without interfering with intuitive scoring.
Experimental results on five benchmarks show that, by fine-tuning less than 3\% of the parameters, Q-Dual achieves performance comparable to fully fine-tuned MLLM-based methods.
\end{abstract}

\section{Introduction}
\label{sec:intro}
Blind image quality assessment (BIQA) aims to predict human perceptual quality without access to pristine reference images. As a foundational perceptual metric, visual quality and saliency modeling plays a pivotal role across diverse 2D and immersive 3D multimedia domains~\cite{zheng2026robust,hao2026ovsqa}, serving as an evaluation benchmark, optimization objective, and human-preference reward signal for image generation, image restoration, and image super-resolution.
With the rapid advent of Multimodal Large Language Models (MLLMs) and reasoning-oriented post-training, the community is no longer satisfied with black-box regressors~\cite{Tang_2026_CVPR,tang2026lifeiqaboostingblindimage,tang2025fspn} that output only an opaque scalar score, but increasingly demands human-interpretable, degradation-grounded rationales alongside accurate ratings.
Recently, reinforcement learning (RL) frameworks based on Group Relative Policy Optimization (GRPO)~\cite{shao2024deepseekmathpushinglimitsmathematical} have emerged as a promising paradigm for reasoning-driven BIQA.
For instance, VisualQuality-R1~\cite{wu2025visualqualityr1reasoninginducedimagequality} formulates BIQA as reinforcement learning to rank by optimizing pairwise quality comparisons with continuous fidelity rewards. Similarly, Q-Insight~\cite{li2025qinsight} uses GRPO to jointly optimize a shared policy for image quality assessment and degradation perception. Both methods generalize well across datasets and adopt a single reasoning-before-scoring pipeline.

However, forcing explicit reasoning before scoring introduces a potential trade-off with holistic visual perception. To investigate this effect without task-specific format priors, we evaluate four general-purpose MLLMs, namely Qwen3.5-2B~\cite{qwenteam2026qwen35omnitechnicalreport}, InternVL3.5-2B~\cite{wang2025internvl35advancingopensourcemultimodal}, Gemma-3-4B~\cite{gemmateam2025gemma3technicalreport}, and Qwen2.5-VL-3B~\cite{bai2025qwen25vltechnicalreport}, on five BIQA benchmarks under two modes, direct scoring and reasoning before scoring. As shown in Fig.~\ref{fig_1}(a), the reasoning mode yields lower
average SRCC than the direct mode on most benchmarks, with
particularly pronounced scoring errors observed in the examples
of Qwen3.5-2B and InternVL3.5-2B in Fig.~\ref{fig_1}(b) and (c). This pattern echoes verbal overshadowing in human cognition, aligning with recent observations that explicit verbalization can bias perceptual judgment in MLLMs~\cite{NEURIPS2025_777db387}.


To address this problem, we propose Q-Dual, a decoupled fast-slow reinforcement learning framework that jointly trains two complementary pathways within a shared MLLM. Given an input image, the two pathways run in parallel under distinct prompts: a fast pathway directly predicts a holistic quality score from the shared visual tokens, while a slow pathway diagnoses the distortion type and severity, describes visual evidence, and predicts an analytical score. To prevent the slow pathway from learning a shortcut that simply copies the fast score, we isolate the two pathways in both attention and advantage, keeping the fast score invisible to the slow pathway and optimizing each pathway with its own group-relative advantage. Unlike simply prompting an MLLM twice at inference, Q-Dual jointly optimizes the shared parameters via pathway-specific rewards, enabling degradation supervision from the slow pathway to strengthen the shared visual representation while preserving independent fast scoring. Moreover, Q-Dual only fine-tunes low-rank adaptation (LoRA)~\cite{hu2021loralowrankadaptationlarge} adapters and the vision-language merger, updating less than 3\% of the parameters required by full fine-tuning. Our main contributions are summarized as follows:
\begin{itemize}
\item We discover a conflict between prediction accuracy and explicit reasoning when applying pretrained MLLMs to BIQA. Reasoning before scoring consistently degrades correlation with human judgments, while direct scoring achieves higher accuracy without providing visual evidence.
\item We propose a decoupled fast-slow reinforcement learning framework that pairs direct holistic scoring with degradation-grounded reasoning. To prevent single-sequence score copying, we train the two pathways with isolated attention, separate GRPO advantages, and pathway-specific rewards for score accuracy and distortion diagnosis.
\item Extensive experiments on five benchmarks show that, by fine-tuning less than 3\% of the parameters, Q-Dual achieves performance comparable to fully fine-tuned MLLM-based methods.
\end{itemize}
\section{Related Work}
\label{sec:related}
\subsection{Multimodal Large Language Models}
Early open-source Multimodal Large Language Models (MLLMs), such as LLaVA~\cite{NEURIPS2023_6dcf277e}, bridge a pretrained vision encoder and a large language model via a lightweight projection layer for visual instruction tuning.
To preserve fine-grained spatial details, Qwen2.5-VL~\cite{bai2025qwen25vltechnicalreport} introduces native dynamic-resolution ViT processing with window attention, while InternVL3.5~\cite{wang2025internvl35advancingopensourcemultimodal} and Qwen3.5~\cite{qwenteam2026qwen35omnitechnicalreport} further advance cross-modal alignment and versatile visual representation.
Meanwhile, compact architectures including SmolVLM~\cite{marafioti2025smolvlmredefiningsmallefficient} and Gemma~3~\cite{gemmateam2025gemma3technicalreport} employ token-efficient visual compression for lightweight deployment.
Beyond supervised instruction tuning, DeepSeek-R1~\cite{Guo_2025} leverages Group Relative Policy Optimization (GRPO)~\cite{shao2024deepseekmathpushinglimitsmathematical} with verifiable rewards to elicit chain-of-thought (CoT) reasoning without a value critic.
Following this paradigm, Vision-R1~\cite{huang2025visionr1} and R1-Onevision~\cite{yang2025r1onevision} extend GRPO to multimodal tasks via cold-start reasoning initialization and cross-modal formalization.
However, forcing explicit pre-answer CoT reasoning in MLLMs reduces attention to continuous visual inputs and amplifies hallucinations, limiting their reliability on fine-grained visual perception tasks.

\begin{figure*}[t]
\centering
\includegraphics[width=\textwidth]{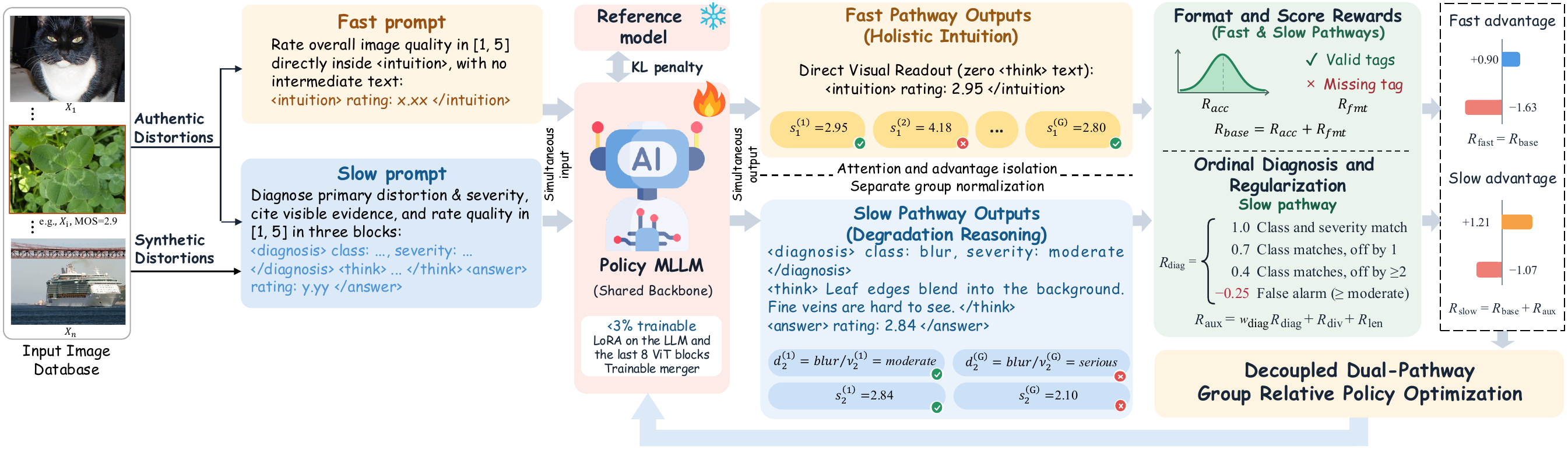}
\caption{\textbf{Overview of the proposed Q-Dual framework.} The shared policy MLLM receives pathway-specific prompts and generates attention-isolated rollout groups: direct holistic scores in the fast pathway and structured distortion diagnoses with visual evidence in the slow pathway. Pathway-specific rewards then yield separate group advantages to fine-tune the shared backbone via dual-pathway GRPO with lightweight LoRA.}
\label{fig_2}

\end{figure*}

\subsection{Blind Image Quality Assessment}
Unlike full-reference metrics that measure structural or graph-represented distribution similarity against pristine references~\cite{shen2024graph}, deep BIQA methods have evolved from task-specific regressors to MLLM-driven frameworks.
Early networks generate content-aware weights via hyper-networks in HyperIQA~\cite{su2020hyperiqa} or model multi-scale dependencies with Transformers in MUSIQ~\cite{ke2021musiq} and MANIQA~\cite{yang2022maniqa}.
Recent studies further improve perceptual generalization through quality adversarial learning~\cite{zhou2025blind}, abductive counterfactual causal inference~\cite{shen2025causal}, and contrastive vision-language prompting in CLIP-IQA+~\cite{wang2023clipiqa}, yet these models output only scalar scores without interpretable explanations.
With MLLMs, Q-Align~\cite{wu2023qalign} and DeQA-Score~\cite{you2025deqa} cast quality regression as discrete level expectation or soft score distribution learning via SFT, whereas VisualQuality-R1~\cite{wu2025visualqualityr1reasoninginducedimagequality} and Q-Insight~\cite{li2025qinsight} adopt GRPO for pairwise ranking and joint score-degradation perception.
However, existing reasoning MLLMs overlook how reasoning before scoring biases holistic assessment.

\section{Methodology}
\label{sec:method}
\subsection{Overview}
\label{sec:overview}
The overall framework of Q-Dual is illustrated in Fig.~\ref{fig_2}.
During training, authentic-distortion images are fed into both the fast and slow pathways of a shared policy MLLM, whereas synthetic-distortion images are routed exclusively to the slow pathway.
Under isolated causal attention, the fast pathway directly generates groups of holistic quality scores $s_1$ without intermediate reasoning.
Meanwhile, the slow pathway generates structured distortion diagnoses and visual evidence to predict quality scores $s_2$ independently of $s_1$.
Subsequently, the two rollout groups are evaluated by their corresponding reward functions to compute separate group-normalized advantages.
The shared policy model is then optimized via decoupled dual-pathway GRPO, regularized by a KL penalty against the frozen reference model.
During inference, Q-Dual executes both pathways in parallel on each test image and combines $s_1$ and $s_2$ via adaptive weighted fusion to produce the final quality score alongside explicit degradation reasoning.

\subsection{Decoupled Dual-Pathway Architecture}
\label{sec:dual_arch}
As illustrated in Fig.~\ref{fig_1}, direct scoring yields more accurate scores but provides no evidence for its judgment, whereas reasoning before scoring provides interpretable evidence at the cost of scoring accuracy.
To combine both strengths, an intuitive approach is to generate fast intuition ($s_1$) and slow reasoning ($s_2$) within a single sequence.
However, as shown in Fig.~\ref{fig_3}, under causal attention and a shared sequence-level GRPO advantage, the model learns to copy $s_1$ directly into $s_2$, and the reasoning degenerates into a few repetitive templates.
Therefore, we design a decoupled dual-pathway architecture that separates both generation contexts and policy advantages on a shared vision-language backbone.


As depicted in Fig.~\ref{fig_2}, for each input image $X_i$ paired with a pathway prompt $P_{\text{fast}}$ or $P_{\text{slow}}$, the policy model $\pi_\theta$ independently generates a group of $G$ responses:
\begin{equation}
o_{\text{fast}}^{(g)} \sim \pi_\theta(\cdot \mid X_i, P_{\text{fast}}), \quad o_{\text{slow}}^{(g)} \sim \pi_\theta(\cdot \mid X_i, P_{\text{slow}}),
\label{eq:rollout}
\end{equation}
where $g \in \{1, \dots, G\}$ indexes the responses within each group.
In the fast pathway, each response $o_{\text{fast}}^{(g)}$ directly attends to visual tokens and outputs only the holistic quality score $s_1^{(g)}$ within \texttt{<intuition>}, avoiding verbal overshadowing from intermediate text.
Decoded independently of $s_1^{(g)}$, each response $o_{\text{slow}}^{(g)}$ in the slow pathway predicts the primary distortion class and ordinal severity $(d^{(g)}, v^{(g)})$ in \texttt{<diagnosis>}, provides concise visual evidence in \texttt{<think>}, and outputs the analytical score $s_2^{(g)}$ in \texttt{<answer>} when MOS is available.
\textbf{Advantage isolation.} In a single sequence, all tokens share one sequence-level advantage: if a response gives an accurate score but a wrong diagnosis, the diagnosis penalty also suppresses the accurate score, and vice versa. To eliminate this interference, we compute group-relative advantages separately within each pathway $k \in \{\text{fast}, \text{slow}\}$:
\begin{equation}
A_k^{(g)} = \frac{R_k^{(g)} - \mu_k}{\mathrm{std}_k + \varepsilon}, \quad \mu_k = \frac{1}{G}\sum_{j=1}^{G} R_k^{(j)},
\label{eq:adv}
\end{equation}
where $R_k^{(g)}$ denotes the pathway-specific reward of the $g$-th response, $\mathrm{std}_k$ is the standard deviation of the $G$ rewards within pathway $k$, and $\varepsilon > 0$ ensures numerical stability. Through separate group normalization, auxiliary diagnosis and regularization rewards only shape the relative advantages among slow responses without perturbing the reward statistics of the fast group. Both pathways then update the trainable parameters of $\pi_\theta$ via GRPO, regularized by a KL penalty against the frozen reference model $\pi_{\text{ref}}$. Despite attention and advantage isolation, both pathways share the visual adapters and merger, allowing slow diagnosis gradients to refine visual features of the fast pathway.


\subsection{Pathway-Specific Reward Design}

As shown in Fig.~\ref{fig_2}, both pathways are optimized using a format reward and a score accuracy reward for quality prediction. The slow pathway additionally incorporates an ordinal diagnosis reward and reasoning regularization to encourage accurate distortion perception and discourage repetitive and excessively verbose reasoning.

\textbf{Format reward.}
We use a binary format reward $R_{\mathrm{fmt}} \in \{0, 1\}$ to verify whether each response follows its prompt structure: the fast pathway outputs only \texttt{<intuition>}, while the slow pathway outputs \texttt{<diagnosis>} and \texttt{<think>}, followed by \texttt{<answer>} when MOS is available.

\textbf{Score accuracy reward.} To give progressively higher credit to predictions closer to the ground-truth quality score $y$, we use a Gaussian reward:
\begin{equation}
R_{\text{acc}}(s, y) = \exp\!\left(-\frac{(s - y)^2}{2\sigma^2}\right),
\label{eq:acc}
\end{equation}
where $s$ is the predicted score, $\sigma = 0.35$ controls error tolerance, and $R_{\text{acc}} = 0$ when MOS is unavailable.

\textbf{Ordinal diagnosis reward.} We define $R_{\mathrm{diag}}$ over six distortion classes and five ordinal severity levels (plus \texttt{null} for clean images) in \texttt{<diagnosis>}. On distorted images with a matched class, $R_{\mathrm{diag}}$ assigns $1.0$, $0.7$, or $0.4$ for severity errors of $0$, $1$, or at least $2$ levels, and $0$ for mismatched classes. On clean images, $R_{\mathrm{diag}}$ assigns $1.0$ for predicting \texttt{null} and $-0.25$ for false alarms of moderate or higher severity ($0$ otherwise), discouraging the hallucinated defects in Fig.~\ref{fig_1}.

\textbf{Reasoning regularization.} To discourage the template collapse in Fig.~\ref{fig_3}, $R_{\text{div}} \in [-0.30, 0]$ penalizes normalized \texttt{<think>} rationales repeated at least three times across the $G$ group responses or matching generic boilerplate phrases. Meanwhile, for a rationale of $L$ words, $R_{\text{len}} = -\min(0.5,\, 0.01\max(0, L - 80))$ penalizes overly verbose explanations.

\textbf{Overall rewards.}
Let $R_{\mathrm{base}} = R_{\mathrm{fmt}} + R_{\mathrm{acc}}$. The overall pathway rewards are formulated as:
\begin{equation}
\begin{aligned}
R_{\mathrm{fast}} &= R_{\mathrm{base}}^{\mathrm{fast}},\\
R_{\mathrm{slow}} &= R_{\mathrm{base}}^{\mathrm{slow}} + R_{\mathrm{aux}},\\
R_{\mathrm{aux}} &= w_{\mathrm{diag}} R_{\mathrm{diag}} + R_{\mathrm{div}} + R_{\mathrm{len}},
\end{aligned}
\label{eq:reward}
\end{equation}
where $w_{\mathrm{diag}}$ controls the contribution of the ordinal diagnosis reward in the slow pathway.

\subsection{Score Estimation during Inference}
\label{sec:training}
During inference, both pathway prompts are fed in parallel to the shared MLLM, and following Q-Align~\cite{wu2023qalign} and DeQA-Score~\cite{you2025deqa}, each pathway estimates a continuous score $s_1, s_2 \in [1, 5]$ via place-value-weighted expectations over the rating digit tokens. The final score $\hat{s}$ is then computed via adaptive fusion:
\begin{equation}
\hat{s} = (1 - w)\,s_1 + w\,s_2, \; w = \frac{c_2}{c_1 + c_2} + \delta(v),
\label{eq:fusion}
\end{equation}
where $c_k$ averages $\exp(-H)$ over the rating digits of pathway $k$ with token entropy $H$, and $w$ is clipped to $[0.1, 0.9]$. The severity shift $\delta(v)$ is set to $-0.12$ when $v = \text{null}$ to favor $s_1$ on clean images, and rises monotonically from $0$ to $0.20$ across the five severity levels to assign greater weight to $s_2$ on degraded images.

\begin{table*}[t]
\centering
\caption{\textbf{PLCC / SRCC comparison on five BIQA benchmarks between Q-Dual and competitive IQA methods.} All methods except handcrafted and zero-shot ones are trained on the \textbf{KonIQ dataset}. $\dagger$ denotes models jointly trained with 7,000 distortion-labeled images from DQ-495K following the setting of Q-Insight~\cite{li2025qinsight}, while Q-Dual fine-tunes less than 3\% of parameters via LoRA. The best and second-best results are highlighted in \textbf{bold} and \underline{underlined}.}
\label{table_1}
\setlength{\tabcolsep}{5pt}
\renewcommand{\arraystretch}{1.15}

\resizebox{\textwidth}{!}{%
\begin{tabular}{@{}l|l|ccccc|c@{}}
\toprule
Category & Methods & KonIQ & SPAQ & KADID & PIPAL & AGIQA & Avg. \\
\midrule
\multirow{2}{*}{Handcrafted}
& NIQE~\cite{mittal2013niqe}
& 0.533 / 0.530 & 0.679 / 0.664 & 0.468 / 0.405 & 0.195 / 0.161 & 0.560 / 0.533 & 0.487 / 0.459 \\
& BRISQUE~\cite{mittal2012brisque}
& 0.225 / 0.226 & 0.490 / 0.406 & 0.429 / 0.356 & 0.267 / 0.232 & 0.541 / 0.497 & 0.390 / 0.343 \\
\midrule
\multirow{4}{*}{\shortstack[l]{Non-MLLM\\Deep-learning}}
& NIMA~\cite{talebi2018nima}
& 0.896 / 0.859 & 0.838 / 0.856 & 0.532 / 0.535 & 0.390 / 0.399 & 0.715 / 0.654 & 0.674 / 0.661 \\
& MUSIQ~\cite{ke2021musiq}
& 0.924 / 0.929 & 0.868 / 0.863 & 0.575 / 0.556 & 0.431 / 0.431 & 0.722 / 0.630 & 0.704 / 0.682 \\
& MANIQA~\cite{yang2022maniqa}
& 0.849 / 0.834 & 0.768 / 0.758 & 0.499 / 0.465 & 0.457 / 0.452 & 0.723 / 0.636 & 0.659 / 0.629 \\
& CLIP-IQA+~\cite{wang2023clipiqa}
& 0.909 / 0.895 & 0.866 / 0.864 & 0.653 / 0.654 & 0.427 / 0.419 & 0.736 / 0.685 & 0.718 / 0.703 \\
\midrule
\multirow{3}{*}{\shortstack[l]{Zero-shot\\MLLM}}
& Qwen2.5-VL-7B (Direct)~\cite{bai2025qwen25vltechnicalreport}
& 0.771 / 0.710 & 0.871 / 0.867 & 0.673 / 0.689 & 0.399 / 0.408 & 0.800 / 0.743 & 0.703 / 0.683 \\
& Qwen2.5-VL-7B (Reasoning)~\cite{bai2025qwen25vltechnicalreport}
& 0.721 / 0.665 & 0.818 / 0.819 & 0.647 / 0.646 & 0.348 / 0.353 & 0.759 / 0.673 & 0.659 / 0.631 \\
& Qwen2.5-VL-7B (Fusion)~\cite{bai2025qwen25vltechnicalreport}
& 0.775 / 0.713
& 0.867 / 0.860
& 0.677 / 0.683
& 0.389 / 0.396
& 0.800 / 0.730
& 0.702 / 0.676 \\
\midrule
\multirow{6}{*}{\shortstack[l]{Fine-tuned\\MLLM}}
& C2Score-7B~\cite{zhu2024c2score}
& 0.923 / 0.910 & 0.867 / 0.860 & 0.500 / 0.453 & 0.354 / 0.342 & 0.777 / 0.671 & 0.684 / 0.647 \\
& Q-Align-7B~\cite{wu2023qalign}
& \underline{0.941} / \underline{0.940} & 0.886 / 0.887 & 0.674 / 0.684 & 0.403 / 0.419 & 0.772 / 0.735 & 0.735 / 0.733 \\
& DeQA-Score-7B~\cite{you2025deqa}
& \textbf{0.953} / \textbf{0.941} & 0.895 / 0.896 & 0.694 / 0.687 & \underline{0.472} / \textbf{0.478} & 0.809 / 0.729 & 0.765 / 0.746 \\
\cmidrule{2-8}
& VisualQuality-R1-7B~\cite{wu2025visualqualityr1reasoninginducedimagequality}
& 0.910 / 0.896 & 0.889 / 0.892 & 0.703 / 0.712 & 0.451 / 0.441 & 0.817 / 0.760 & 0.754 / 0.740 \\
& Zoom-IQA-7B~\cite{liang2026zoomiqa}
& 0.938 / 0.922 & 0.902 / 0.900 & 0.701 / 0.700 & 0.468 / 0.465 & 0.816 / 0.765 & 0.765 / 0.750 \\
& Q-Insight-7B$^{\dagger}$~\cite{li2025qinsight}
& 0.933 / 0.916 & \underline{0.907} / \underline{0.905} & \underline{0.742} / \underline{0.736} & \textbf{0.486} / \underline{0.474} & 0.811 / 0.764 & \textbf{0.776} / \underline{0.759} \\
\midrule
\multirow{2}{*}{Ours}
& Q-Dual-3B$^{\dagger}$ (LoRA)
& 0.916 / 0.898 & 0.901 / 0.900 & 0.694 / 0.692 & 0.394 / 0.395 & \textbf{0.836} / \underline{0.767} & 0.748 / 0.730 \\
& Q-Dual-7B$^{\dagger}$ (LoRA)
& 0.928 / 0.912 & \textbf{0.908} / \textbf{0.907} & \textbf{0.745} / \textbf{0.752} & 0.461 / 0.462 & \underline{0.832} / \textbf{0.771} & \underline{0.775} / \textbf{0.761} \\
\bottomrule
\end{tabular}
}

\par\smallskip
\begin{minipage}{\textwidth}
\footnotesize
\textit{Note:} Fusion denotes the arithmetic mean of
direct and reasoning-based predictions in the zero-shot setting.
\end{minipage}

\end{table*}

\section{Experiments}
\label{sec:exp}
\textbf{Datasets and Metrics.}
We evaluate Q-Dual across five BIQA benchmarks spanning four categories: (a) in-the-wild authentic distortions, including KonIQ~\cite{hosu2020koniq} and SPAQ~\cite{fang2020spaq}; (b) synthetic distortions from KADID-10k~\cite{lin2019kadid}; (c) model-processed distortions from PIPAL~\cite{gu2020pipal}; and (d) AI-generated images from AGIQA-3K~\cite{li2024agiqa}.
Following Q-Insight~\cite{li2025qinsight}, we train Q-Dual on approximately 7,000 KonIQ training images with MOS normalized into $[1, 5]$ and auxiliary distortion tags, together with 7,000 single-distortion images from DQ-495K~\cite{you2024dq495k}.
The KonIQ test split and the remaining four benchmarks are used for in-domain and out-of-distribution (OOD) evaluation, respectively.
We adopt Spearman rank-order correlation coefficient (SRCC) and Pearson linear correlation coefficient (PLCC) as evaluation metrics.

\textbf{Implementation Details.}
We adopt Qwen2.5-VL-Instruct (3B and 7B)~\cite{bai2025qwen25vltechnicalreport} as our base models.
For parameter-efficient adaptation, we apply LoRA ($r = 32$, $\alpha = 64$) to the language model and the last eight ViT blocks while fully fine-tuning the vision-language merger, updating less than $3\%$ of the total parameters.
In the GRPO algorithm, the rollout group size $G$ is set to $8$ and the KL penalty coefficient is set to $3 \times 10^{-3}$.
The score tolerance $\sigma$ is set to $0.35$, while the diagnosis weight $w_{\mathrm{diag}}$ is set to $0.35$ with MOS supervision and $1.0$ without MOS.
After brief cold-start format initialization, the model is trained for $3$ epochs using AdamW with an initial learning rate of $6 \times 10^{-6}$ and cosine decay.




\begin{figure}[!t]
\centering
\includegraphics[width=0.9\columnwidth]{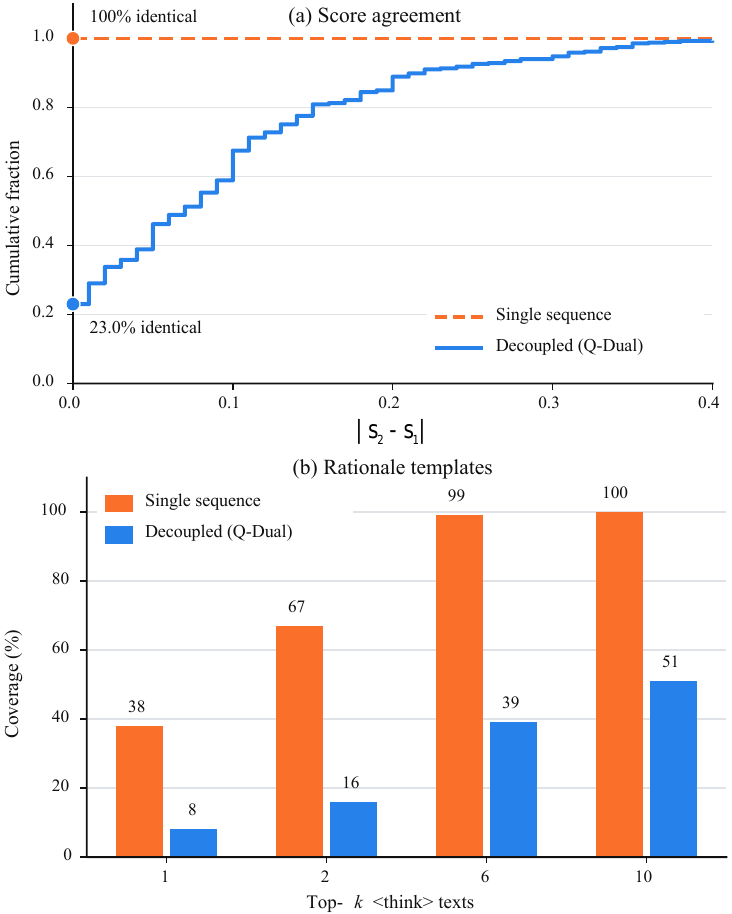}
\caption{\textbf{Collapse diagnosis of single-sequence
and decoupled training.}
(a) Cumulative distribution of $|s_2-s_1|$ for
the 3B models across five BIQA benchmarks.
The proportion of identical predictions decreases
from 100\% under single-sequence training to 23\%
under Q-Dual.
(b) Cumulative coverage of the top-$k$ most
frequent \texttt{<think>} rationales, illustrating
the improved reasoning diversity of Q-Dual.}
\label{fig_3}
\end{figure}
\subsection{Comparison with State-of-the-Art Methods}
\label{sec:main_results}
Table~\ref{table_1} compares Q-Dual with handcrafted metrics, non-MLLM regressors, zero-shot MLLM baselines, and fine-tuned 7B MLLMs across five benchmarks. Consistent with Fig.~\ref{fig_1}, zero-shot Qwen2.5-VL-7B degrades across all five datasets when prompted to reason before scoring ($0.683 \rightarrow 0.631$ in average SRCC), and naively averaging both zero-shot predictions (\textit{Fusion}, $0.676$) still underperforms direct scoring ($0.683$). In contrast, by jointly optimizing both pathways while updating less than $3\%$ of the parameters via LoRA, Q-Dual-7B elevates average performance to $0.775$ / $0.761$, matching full-parameter Q-Insight-7B ($0.776$ / $0.759$) and outperforming all other baselines. Although SFT regressors such as DeQA-Score-7B fit in-domain KonIQ more closely, Q-Dual-7B generalizes better to out-of-distribution (OOD) benchmarks and ranks first on SPAQ, KADID, and AGIQA. Meanwhile, Q-Dual-3B surpasses all non-MLLM methods, matches full-parameter Q-Align-7B on average, and achieves the best PLCC on AGIQA.

\begin{figure}[!t]
\centering
\includegraphics[width=\columnwidth]{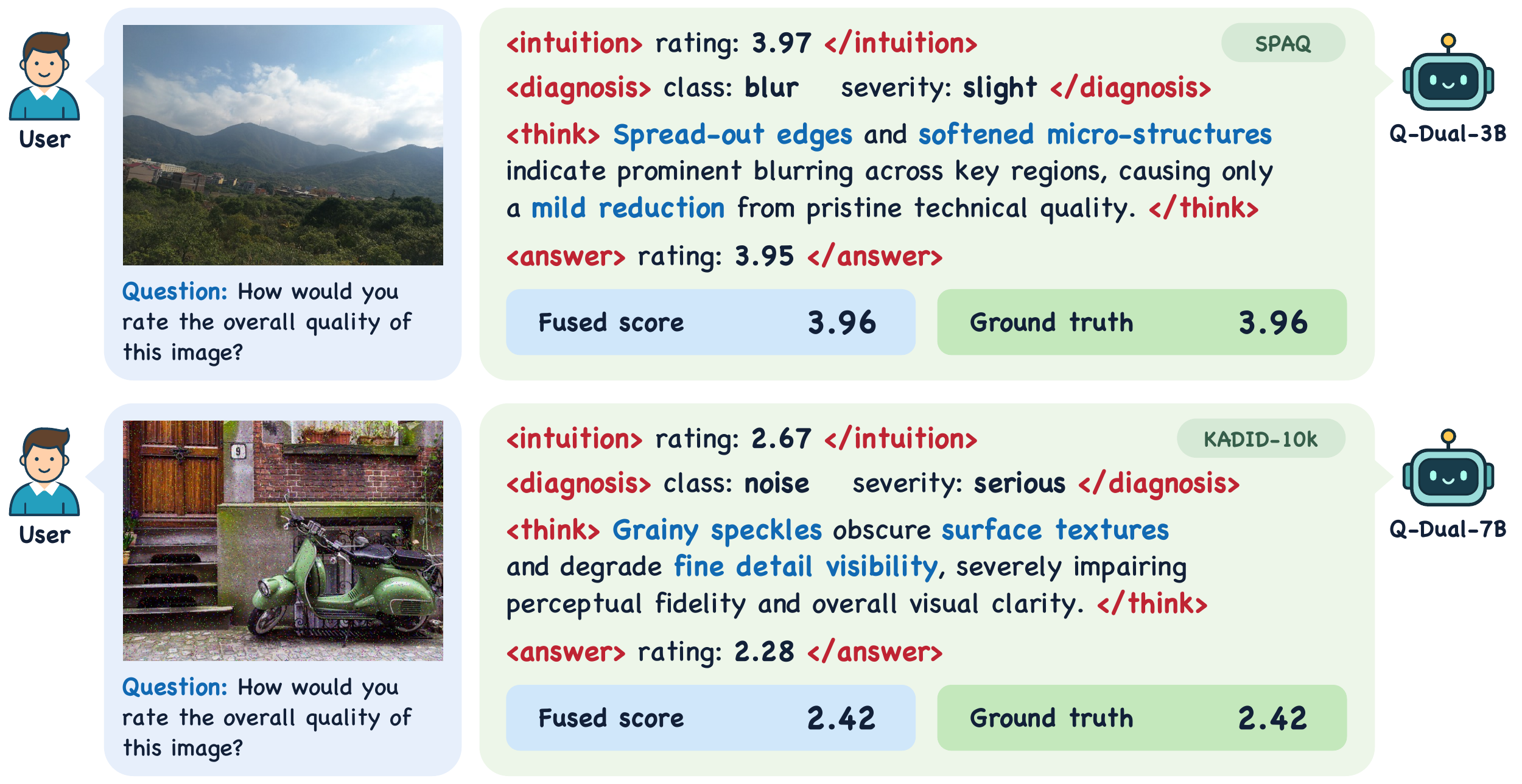}
\caption{\textbf{Score rating and degradation reasoning results of our Q-Dual.} Q-Dual accurately diagnoses distortion types and severity levels, cites concrete visual evidence, and fuses the fast intuitive and slow analytical ratings to match the ground-truth quality scores.}
\label{fig_4}

\end{figure}

Fig.~\ref{fig_4} further illustrates two qualitative examples on unseen OOD benchmarks. In the top case from SPAQ, Q-Dual-3B identifies slight blur from softened micro-structures, where the intuitive score ($3.97$) and analytical score ($3.95$) closely agree to yield a fused score of $3.96$. In the bottom case from KADID-10k, where the fast rating of Q-Dual-7B ($2.67$) slightly overestimates a noisy image, the slow pathway diagnoses serious noise from grainy speckles ($2.28$), and adaptive fusion calibrates the final prediction to $2.42$, matching the ground truth. These cases show that Q-Dual provides accurate scores and faithful degradation-grounded explanations.


\begin{table}[!t]
\centering
\caption{SRCC of 3B variants. The fast and slow rows report scores from each pathway before fusion.}
\label{table_2}
\footnotesize
\setlength{\tabcolsep}{5pt}
\resizebox{\columnwidth}{!}{%
\begin{tabular}{@{}lcccc@{}}
\toprule
Variant & KonIQ & SPAQ& KADID  & AGIQA\\
\midrule
w/o diagnosis reward    & 0.893 & 0.896 &0.680  & 0.765\\
Single sequence                  & 0.897 & 0.893 &0.683  & 0.766\\
Fast pathway ($s_1$)               & 0.898 & 0.897  &0.681& 0.771\\
Slow pathway ($s_2$)               & 0.895 & 0.900  &0.686& 0.760\\
w/o ViT LoRA \& merger tuning    & 0.850 & 0.898  &0.690& 0.759\\
Q-Dual-3B        & 0.898 & 0.900&0.692  & 0.767\\
\bottomrule
\end{tabular}%
}
\end{table}

\begin{table}[!t]
\centering
\caption{Efficiency comparison between Q-Insight-7B and Q-Dual-7B on the same Qwen2.5-VL-7B backbone.}
\label{table_3}
\footnotesize
\setlength{\tabcolsep}{3pt}
\renewcommand{\arraystretch}{1.25}
\resizebox{\columnwidth}{!}{%
\begin{tabular}{@{}lcccc@{}}
\toprule
Method & Tuned Params & Epochs  & Time & Avg.\ SRCC \\
\midrule
Q-Insight-7B~\cite{li2025qinsight} & 8,292M (100\%) & 10  & 2.33\,s & 0.759 \\
Q-Dual-7B (Ours) & \textbf{130.9M (1.6\%)} & \textbf{3}  & \textbf{1.93\,s} & \textbf{0.761} \\
\bottomrule
\end{tabular}%
}
\end{table}

\subsection{Ablation Studies}
\label{sec:ablation}
\textbf{Effect of pathway decoupling.}
To validate pathway decoupling, we compare Q-Dual-3B with a single-sequence variant. This variant outputs the intuitive score, the diagnosis rationale, and the analytical score sequentially in one response under a shared GRPO advantage. As shown in Fig.~\ref{fig_3}(a), the greedy intuitive and analytical scores satisfy $|s_2 - s_1| = 0$ on $100\%$ of single-sequence outputs, compared with only $23.0\%$ in Q-Dual. In Fig.~\ref{fig_3}(b), the top-$6$ \texttt{<think>} templates cover $99\%$ of single-sequence responses versus $39\%$ in Q-Dual. Table~\ref{table_2} further shows higher SRCC across all benchmarks, rising from $0.893$ to $0.900$ on SPAQ, confirming that decoupling prevents score copying and template collapse.

\textbf{Component-wise ablation.}
To evaluate key training components, Table~\ref{table_2} ablates the ordinal diagnosis reward (\textit{w/o diagnosis reward}) and visual adaptation (\textit{w/o ViT LoRA \& merger tuning}) under identical settings. Removing the diagnosis reward consistently lowers SRCC across KonIQ ($0.898 \rightarrow 0.893$), SPAQ ($0.900 \rightarrow 0.896$), AGIQA ($0.767 \rightarrow 0.765$), and most notably KADID ($0.692 \rightarrow 0.680$), showing that explicit distortion diagnosis enhances the shared quality representation. Freezing the ViT LoRA modules and vision-language merger causes a sharp drop to $0.850$ on KonIQ and $0.759$ on AGIQA, confirming that adapting the visual pathway is essential for fine-grained perceptual assessment.

\textbf{Effect of dual-pathway fusion.}
To examine cross-pathway complementarity, Table~\ref{table_2} compares fused Q-Dual-3B with the standalone scores $s_1$ and $s_2$. The intuitive score $s_1$ achieves higher SRCC on KonIQ ($0.898$ vs.\ $0.895$) and AGIQA ($0.771$ vs.\ $0.760$) by avoiding verbal overshadowing, whereas the analytical score $s_2$ excels on SPAQ ($0.900$ vs.\ $0.897$) and KADID ($0.686$ vs.\ $0.681$) via explicit distortion analysis. Fusing both pathways further boosts KADID to $0.692$ above either single pathway, achieving balanced accuracy alongside grounded visual explanations.

\textbf{Efficiency comparison.}
Table~\ref{table_3} compares Q-Dual-7B with full-parameter Q-Insight-7B on the same Qwen2.5-VL-7B backbone and training data. Q-Dual-7B updates only $130.9$M ($1.6\%$) parameters and converges in $3$ epochs rather than $10$. Moreover, Q-Dual-7B achieves faster single GPU inference ($1.93$\,s vs.\ $2.33$\,s per image) alongside higher average SRCC.

\section{Conclusion}

In this paper, we propose Q-Dual, a decoupled fast-slow reinforcement learning framework for blind image quality assessment. Q-Dual combines intuitive scoring and explicit degradation reasoning through two pathways sharing a common vision-language backbone. By isolating their generation contexts and advantage estimation, Q-Dual prevents score copying and reasoning collapse while enabling joint visual representation learning. Experiments across five benchmarks demonstrate that Q-Dual achieves competitive performance with fully fine-tuned MLLM-based methods while updating fewer than 3\% of its parameters.
\bibliographystyle{IEEEtran}
\bibliography{qdual-data}

\end{document}